\pdfoutput=1
\documentclass[letterpaper]{article} 
\usepackage[preprint]{aaai2027}
\usepackage[hyphens]{url} 
\usepackage{graphicx} 
\usepackage{natbib} 
\usepackage{chapterbib}
\usepackage{caption} 
\usepackage{algorithm}
\usepackage{algorithmic}
\usepackage{amsmath}
\usepackage{booktabs}
\usepackage{multirow}
\usepackage{amssymb}
\usepackage{colortbl}
\definecolor{oursgreen}{RGB}{226,239,218}

\definecolor{arxivlink}{RGB}{0,80,158}
\usepackage[
  colorlinks=true,
  linkcolor=arxivlink,
  citecolor=arxivlink,
  urlcolor=arxivlink,
  hyperfootnotes=false,
  breaklinks=true,
  pdftitle={S2-POEM: Spiking Sparse Networks with Polarity-Encoded Motion Learning for Event-Based Small Object Detection},
  pdfauthor={Rongsheng Xie, Shiman He, Shun Zhao, Changan Li, Miao Li, Nuo Chen}
]{hyperref}
\title{S\textsuperscript{2}-POEM: Spiking Sparse Networks with Polarity-Encoded Motion Learning for Event-Based Small Object Detection}
\author{
    Rongsheng Xie\textsuperscript{\rm 1},
    Shiman He\textsuperscript{\rm 1},
    Shun Zhao\textsuperscript{\rm 1},
    Changan Li\textsuperscript{\rm 1},
    Miao Li\textsuperscript{\rm 1}\corresponding,
    Nuo Chen\textsuperscript{\rm 2}\corresponding
}
\affiliations{
    \textsuperscript{\rm 1}National University of Defense Technology\\
    \textsuperscript{\rm 2}Peking University\\
    \{xierongsheng, heshiman24, zhaoshun227, lichangan25, lm8866\}@nudt.edu.cn,
    chennuo@pku.edu.cn
}

\begin{document}
\maketitle
\pagestyle{plain}
\thispagestyle{plain}

\begin{abstract}
Event-based small object detection (EVSOD) is crucial for scenarios involving high-speed motion and complex backgrounds, such as anti-UAV applications. Since small objects lack appearance cues, existing methods formulate detection as spatiotemporal segmentation. However, they treat polarity merely as a binary input, overlooking the motion cues it encodes. To address this limitation, we propose $\mathrm{S}^{2}$-POEM, a novel spiking sparse convolutional framework for EVSOD. At its core is a POlarity-Encoded Motion learning module (POEM), which decouples positive and negative polarities and leverages spiking neural dynamics to model their asynchronous interactions, thereby enhancing motion-consistent target responses. Moreover, we introduce an Adaptive Integer Leaky Integrate-and-Fire (AI-LIF) neuron, which adapts its leakage dynamics based on event features to accommodate heterogeneous motion patterns. By integrating polarity-encoded motion learning with sparse spike-driven computation, our framework significantly improves feature discrimination while preserving event sparsity, temporal acuity, and inference efficiency. Experiments on the EV-UAV dataset demonstrate that $\mathrm{S}^{2}$-POEM consistently outperforms state-of-the-art methods, achieving improvements of 15.03\% in IoU and 9.45\% in accuracy while delivering superior computational efficiency. These results further validate the effectiveness of spiking neural dynamics as a native and parameter-efficient mechanism for polarity-encoded motion learning.
\end{abstract}

\begin{links}
    \link{Code}{https://github.com/Qtds-x/S2-POEM}
\end{links}

\begin{figure}[!t]
\centering
\includegraphics[width=0.92\columnwidth]{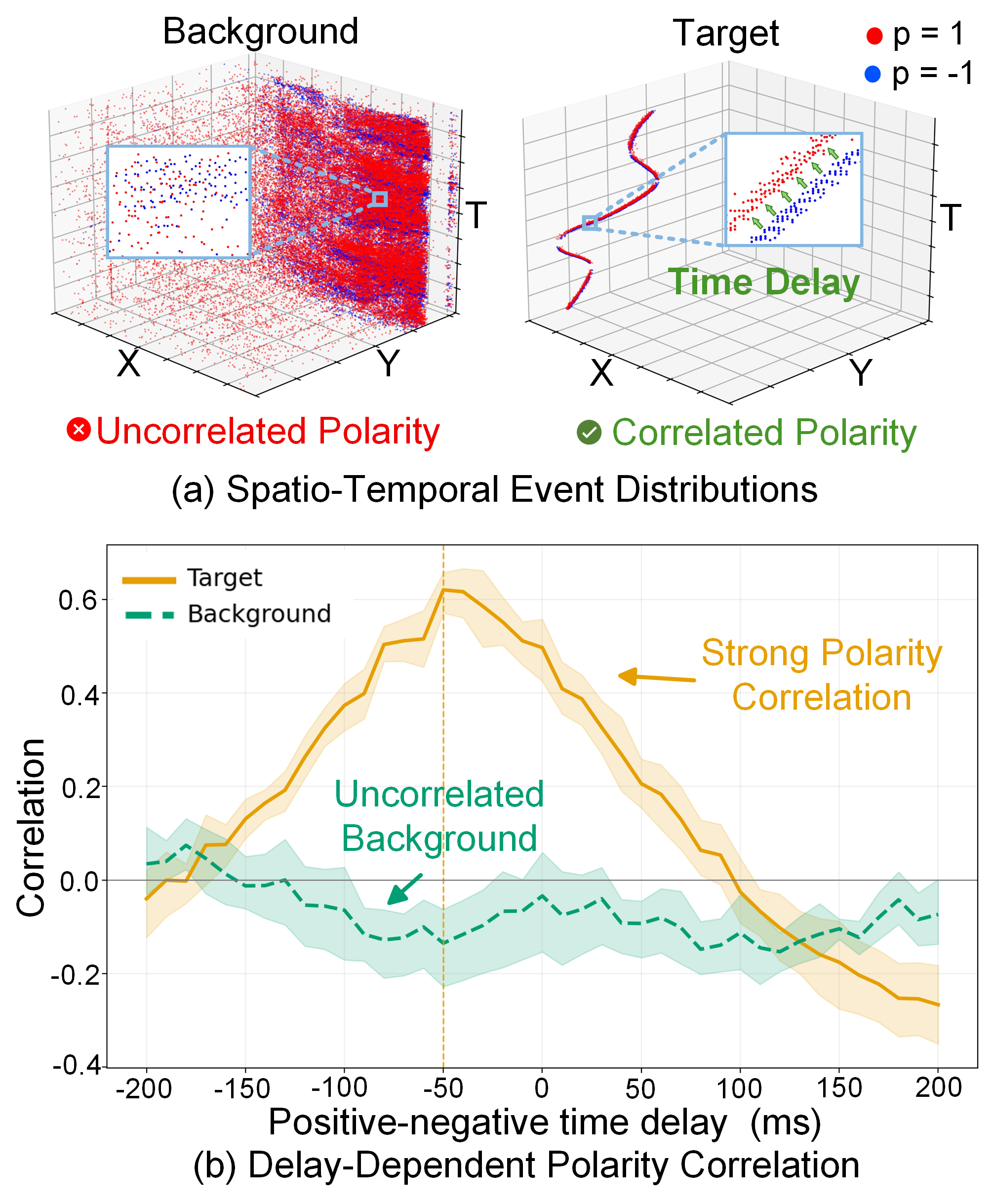}
\caption{Spatiotemporal Polarity Correlation. (a) Target events exhibit correlated positive and negative polarities with an intrinsic time delay between them, whereas background events appear as irregular, discrete points. (b) Correlation statistics aggregated across multiple samples show that target events develop strong polarity correlation at specific time delays, while background events consistently remain uncorrelated in polarity.}
\label{fig:polarity_analysis}
\end{figure}

\section{Introduction}

Unlike frame-based cameras, bio-inspired event cameras asynchronously capture pixel-wise brightness changes, offering high dynamic range (up to 120~dB) and microsecond-level temporal resolution ($\geq 10^{6}$~Hz)~\cite{gehrigLowLatencyAutomotiveVision2024}. These characteristics make them particularly suitable for object detection, especially under high-speed motion or extreme lighting conditions, such as those encountered in anti-UAV applications~\cite{magriniDroneDetectionEvent2025}.

Despite the fine-grained spatiotemporal information carried by event streams, event-based small object detection (EVSOD) still faces the following challenges: (1) small targets provide limited appearance cues and are easily overwhelmed by background clutter; (2) their complex and nonlinear motion makes accurate detection particularly difficult; (3) the events they generate are spatially sparse and temporally asynchronous, complicating coherent spatiotemporal modeling. Frame-based and voxel-based representations aggregate events into synchronous images or regular spatiotemporal grids, respectively, compromising native sparsity and fine-grained temporal information through accumulation or quantization~\cite{gallegoEventBasedVisionSurvey2022,fanEventPillarsEfficient2025,kongEventFlyEventCamera2025}. In contrast, point cloud representations preserve the native sparsity, asynchrony, and precise $(x,y,t,p)$ coordinates of event streams~\cite{renSimpleEffectivePoint2024,renRethinkingEfficientPoint2025,yinExploringEventBasedHuman2024}. To compensate for weak appearance cues and exploit long-term motion context, recent state-of-the-art methods formulate EVSOD as spatiotemporal segmentation over event point clouds~\cite{chenEventbasedTinyObject2025,heTowardsPersistenceLearning2026}. Although these methods effectively model the spatiotemporal structure of events, they typically treat polarity merely as an input-level binary attribute, leaving the polarity-encoded motion cues along object trajectories underexplored.

To address this limitation, we revisit the intrinsic mechanism of event generation. An event is triggered when the logarithmic brightness change at a pixel reaches a contrast threshold, with its polarity indicating the direction of the change (positive for brightening, negative for darkening)~\cite{sundarGeneralizedEventCameras2024,yuEventPSRealTime2024,liActiveEventStereo2025}. From a motion perspective, positive and negative polarities jointly characterize the leading and trailing edges of motion, reflecting the directional evolution of dynamic scenes. As shown in Figure~\ref{fig:polarity_analysis}, target events of the two polarities are coupled along their trajectories, exhibiting a stable temporal delay and high cross-polarity correlation. In contrast, background noise exhibits irregular polarity patterns and weak cross-polarity correlation. With intrinsic temporal dynamics, SNNs can naturally integrate asynchronous events and propagate information across neuron timesteps, making them well suited to modeling delayed cross-polarity correlations~\cite{caoSpikingNeuralNetwork2024,renSpikePointEfficient2024,wangSpikeTrackEventBased2026,liSpikeDrivenDiscrete2026}.

Motivated by these observations, we propose $\mathrm{S}^{2}$-POEM, a spiking sparse convolutional framework that fully exploits the polarity-encoded motion information inherent in event streams. Its core POlarity-Encoded Motion learning module (POEM) decouples positive and negative polarities for intra-polarity spatiotemporal aggregation, couples the two branches through shared spiking neurons to enable asynchronous cross-polarity interaction, and dynamically routes the resulting features to enhance motion-consistent target responses. We further introduce an Adaptive Integer Leaky Integrate-and-Fire (AI-LIF) neuron, which generates voxel-wise decay factors from current event features, thereby adapting its temporal dynamics to heterogeneous motion patterns. Built upon sparse convolution~\cite{grahamSubmanifoldSparseConv2018,choyMinkowskiConvNets2019} and spike-driven computation, our framework jointly improves feature discrimination, computational efficiency, and energy efficiency. We instantiate two complementary variants for different deployment priorities: the accuracy-oriented $\mathrm{S}^{2}$-POEM-A and the speed-oriented $\mathrm{S}^{2}$-POEM-F. The main contributions are summarized as follows:
\begin{itemize}

\item We identify polarity-encoded motion as a key discriminative cue for EVSOD and propose $\mathrm{S}^{2}$-POEM to exploit it. POEM is a lightweight, plug-and-play module that delivers consistent gains across diverse backbones.
\item We design the AI-LIF neuron to enhance information capacity through gated decay, enabling adaptive temporal modeling for heterogeneous motion patterns.
\item Experiments on the EV-UAV dataset demonstrate that our method outperforms state-of-the-art methods, achieving improvements of 15.03\% in IoU and 9.45\% in accuracy using only 1.8 M parameters, while achieving 24.87× higher energy efficiency compared to ANNs.
\end{itemize}

\section{Related Work}

\subsection{Object Detection with Event Cameras}

Existing event-based detectors can be broadly categorized by their event representations. Dense approaches convert asynchronous streams into event frames or voxel grids and employ convolutional, recurrent, or Transformer backbones for spatiotemporal modeling. Recent designs improve dense processing through polarity-aware pillar encoding, mixture-of-experts, and adaptation of image detectors to event streams~\cite{fanEventPillarsEfficient2025,wangObjectDetectionMoE2025,torbunovEvRTDETRLatent2025}. Sparse approaches instead process events as dynamic graphs, spike trains, or spatiotemporal point clouds, better preserving their asynchrony and sparsity. Graph neural networks aggregate sparse neighborhoods, whereas SNNs exploit neuronal dynamics and spike-driven computation. Spike-YOLO and EAS-SNN introduce integer-valued neurons and adaptive event sampling~\cite{luoIntegerValuedTrainingSpikeDriven2024,wangEASSNNEndtoEnd2024}, while CREST and HsVT strengthen multi-scale integration and long-term temporal modeling~\cite{maoCRESTEfficientConjointly2025,xuHybridSpikingVision2025}.\hspace{0.6em}EVSOD has recently shifted toward learning motion structures from longer event streams. Ev-SpSegNet formulates detection as event-wise segmentation over spatiotemporal point clouds and captures continuous trajectories using sparse convolution and a spatiotemporal correlation loss~\cite{chenEventbasedTinyObject2025}. FDDNet aligns features across event slices and models long-range dependencies with deformable operations and a state-space model~\cite{liangESODEventBasedSmall2025}, while SpTopoNet improves trajectory continuity through topology-aware modules and constraints~\cite{heTowardsPersistenceLearning2026}. Despite these advances, existing methods predominantly learn motion from event geometry in the $x$--$y$--$t$ space, leaving polarity-encoded motion cues underexplored.

\subsection{Polarity in Motion Perception}

Frame-based vision infers polarity-related motion cues from temporal intensity variations. Temporal-difference networks emphasize signed inter-frame changes, while bio-inspired small-target detectors decompose luminance derivatives into ON (brightening) and OFF (darkening) pathways and correlate delayed responses for motion localization and direction perception~\cite{fangSpatioTemporalContext2026,xuVSTMDVisualMotion2025}. DeepPro models pixel-wise temporal profiles, using rise--fall patterns and long-term correlations to distinguish targets from clutter~\cite{liProbingDeepTemporal2025}. These studies reveal motion cues beyond static appearance, but must reconstruct them from dense frame sequences.\hspace{0.6em}Event cameras instead record polarity natively with each asynchronous brightness change. GET groups events by time and polarity~\cite{pengGETGroupEvent2023}, SDTrack accumulates the two polarities in separate channels~\cite{shanSDTrackBaseline2026}, and POKER constructs polarity-decoupled representations for action recognition~\cite{caoSeeingMotionPolarity2026}. Motion-aware representations further show that simple polarity accumulation can obscure event ordering and motion patterns~\cite{sunMotionAwareEvent2024}. Although these methods demonstrate the value of polarity, its encoded motion structure remains underexploited during feature learning. We address this gap by jointly modeling intra-polarity spatiotemporal context and inter-polarity spiking interactions.

\section{Polarity-Encoded Motion Analysis}
\label{sec:motion_analysis}

Let $L$ denote the log light intensity at a pixel. For a moving target, brightness constancy can be written as $L(x,y,t)=L_0(x-v_x t,y-v_y t)$, yielding $\partial L/\partial t=-\nabla L\cdot\mathbf{v}$, where $\mathbf{v}=(v_x,v_y)$ is the target velocity. An event is triggered when the accumulated log-intensity change reaches $p_i C$, where $p_i\in\{-1,+1\}$ and $C$ is the contrast threshold. For two successive events at the same pixel, a first-order approximation over the event interval $\Delta t_i$ gives $p_iC\approx-\nabla L_i\cdot\mathbf{v}_i\Delta t_i$. This relation reveals two motion cues. First,
\begin{equation}
    p_i=\operatorname{sign}\!\left(-\nabla L_i\cdot\mathbf{v}_i\right),
\end{equation}
showing that polarity carries motion-direction information along the local brightness gradient. Second,
\begin{equation}
    \Delta t_i\approx\frac{C}{\left|\nabla L_i\cdot\mathbf{v}_i\right|},
\end{equation}
showing that the event interval reflects motion intensity: under comparable local gradients, faster projected motion produces denser events. Consequently, the leading and trailing boundaries of a moving target tend to generate opposite-polarity events with a motion-dependent delay.

To characterize this inter-polarity structure, let $s^{+}(t)$ and $s^{-}(t)$ denote the positive- and negative-event count sequences within a local spatiotemporal window. Their Normalized Cross-Correlation Coefficient at delay $\tau$ is
\begin{equation}
    \label{eq:polarity-corr}
    R_{+-}(\tau)=
    \frac{\sum_t\bigl(s^{+}(t)-\bar{s}^{+}\bigr)
    \bigl(s^{-}(t+\tau)-\bar{s}^{-}_{\tau}\bigr)}
    {\sqrt{\sum_t\bigl(s^{+}(t)-\bar{s}^{+}\bigr)^2}
    \sqrt{\sum_t\bigl(s^{-}(t+\tau)-\bar{s}^{-}_{\tau}\bigr)^2}}.
\end{equation}
As shown in Figure~\ref{fig:polarity_analysis}(b), target regions exhibit strong correlation at consistent delays, whereas background activity produces weak and irregular responses. Polarity-aware temporal modeling therefore introduces direction- and rate-related cues beyond positional continuity or topology in the $x$--$y$--$t$ space, enabling velocity-related patterns such as directional consistency and speed smoothness to be implicitly learned without explicit optical-flow estimation.

\begin{figure*}[t]
\centering
\includegraphics[width=0.98\textwidth]{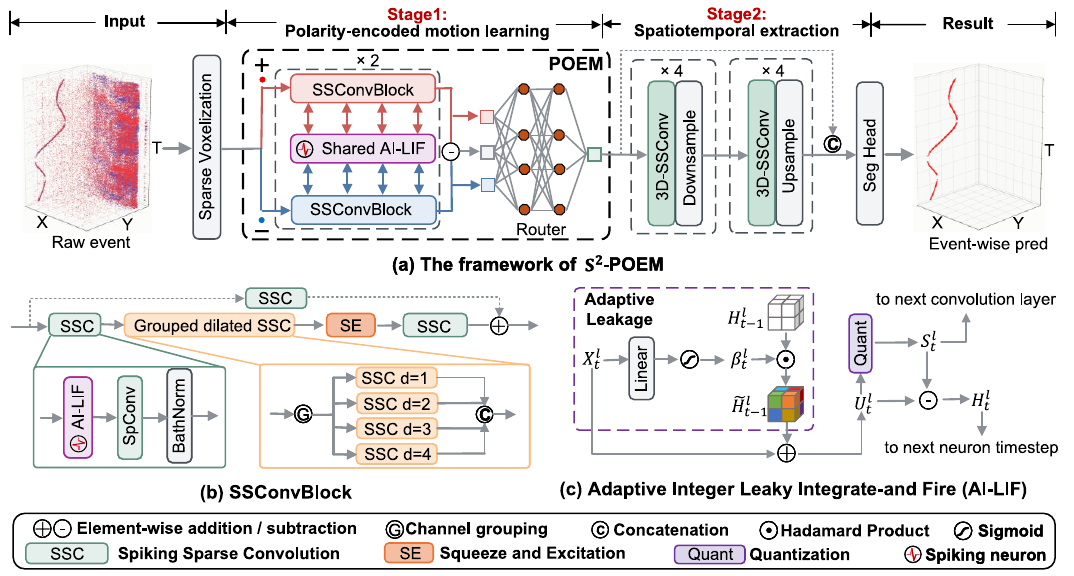}
\caption{Overview of $\mathrm{S}^{2}$-POEM. (a) The framework sparsely voxelizes raw events and performs polarity-encoded motion learning, where shared AI-LIF neurons mediate interaction between the two polarities by transferring neuronal states across different timesteps. POEM routes the resulting motion features, followed by spatiotemporal feature extraction for event-wise segmentation. (b) SSConvBlock combines SSC, grouped dilated SSC, squeeze-and-excitation, and residual fusion; each SSC unit uses AI-LIF, sparse convolution, and batch normalization. (c) AI-LIF predicts voxel-wise leakage from current features, updates and quantizes the membrane response for propagation to the next convolutional layer, and carries the residual state to the next timestep.}
\label{fig:framework}
\end{figure*}

\section{Method}
\label{sec:method}

As shown in Figure~\ref{fig:framework}(a), $\mathrm{S}^{2}$-POEM first converts raw events into sparse voxels~\cite{chenEventbasedTinyObject2025} and then performs polarity-encoded motion learning. Within POEM, positive- and negative-polarity events are processed by two branches equipped with SSConvBlocks for intra-polarity spatiotemporal aggregation. A shared AI-LIF neuron transfers neuronal states between the two polarities to model their asynchronous interaction. A lightweight router then dynamically aggregates the interaction-enhanced motion responses. After POEM, a sparse encoder-decoder performs spatiotemporal feature extraction, followed by a segmentation head for event-wise prediction.

\subsection{Polarity-Encoded Motion Learning Module}
\label{sec:poem}

The POlarity-Encoded Motion learning module (POEM) translates the above observations into a learnable representation through polarity decoupling, intra-polarity aggregation, inter-polarity spiking interaction, and dynamic routing.

\paragraph{Polarity Decoupling.}
For each active voxel $v_i$, events of polarity $p\in\{+,-\}$ are represented as $\mathbf{x}_i^{p}=[\bar{x}_i^{p},\bar{y}_i^{p},\bar{t}_i^{p},\log(1+n_i^{p})]$, where $(\bar{x}_i^{p},\bar{y}_i^{p},\bar{t}_i^{p})$ and $n_i^{p}$ denote their mean spatiotemporal coordinate and event count, respectively. Positive and negative events are then processed in two branches rather than mixed at the input.

\paragraph{\mbox{Intra-Polarity Spatiotemporal Aggregation.}}\hspace{-0.4em}Within~each branch, stacked SSConvBlocks aggregate multi-scale sparse motion context as $\widetilde{\mathbf{F}}_{p}^{l}=\mathcal{A}_{p}^{l}(\mathbf{F}_{p}^{l-1})$, $p\in\{+,-\}$, where $\mathcal{A}_{p}^{l}$ denotes the $l$-th SSConvBlock in polarity branch $p$. This branch-wise aggregation preserves coherent structures within each polarity before their interaction.

\paragraph{Inter-Polarity Spiking Interaction.}
Positive and negative target events are temporally displaced but physically coupled. We map the two polarities to consecutive neuronal timesteps, with $\mathbf{X}_{1}^{l}=\widetilde{\mathbf{F}}_{+}^{l}$ and $\mathbf{X}_{2}^{l}=\widetilde{\mathbf{F}}_{-}^{l}$, and use the residual state of a shared AI-LIF neuron as the interaction carrier via $\mathbf{U}_{2}^{l}=\mathbf{X}_{2}^{l}+\boldsymbol{\beta}_{2}^{l}\odot\mathbf{H}_{1}^{l}$.
Here, $\mathbf{H}_{1}^{l}$ carries the positive-polarity response to the negative-polarity timestep, while the voxel-wise factor $\boldsymbol{\beta}_{2}^{l}$ adaptively controls its retention. Thus, asynchronous cross-polarity interaction is realized through neuronal-state transfer without an additional cross-branch operator.

\paragraph{Dynamic Polarity Routing.}
After repeated aggregation and interaction, we construct
$\mathcal{R}=(\mathbf{F}_{+},\mathbf{F}_{-},\mathbf{F}_{+}-\mathbf{F}_{-})$, which contains the two polarity responses and their relative variation. A lightweight spike-driven router produces
\begin{equation}
    \mathbf{F}_{\mathrm{out}}
    =\mathcal{P}_{2}\!\left(\mathcal{SN}\!\left(
    \mathcal{P}_{1}\!\left(\operatorname{Concat}(\mathcal{R})\right)
    \right)\right),
\end{equation}
where $\mathcal{P}_{1}$ and $\mathcal{P}_{2}$ are point-wise projections. This input-conditioned routing adaptively emphasizes the polarity response or relation most informative for subsequent detection.

\subsection{AI-LIF Spiking Neuron}
\label{sec:ailif}

To reduce the information loss of binary firing while retaining spike-driven computation, the Integer Leaky Integrate-and-Fire (I-LIF) neuron~\cite{luoIntegerValuedTrainingSpikeDriven2024} uses multi-level activations during training. At layer $l$ and neuronal timestep $t$, its dynamics are
\begin{align}
    \mathbf{U}_{t}^{l}
    &=\mathbf{X}_{t}^{l}+\beta^{l}\mathbf{H}_{t-1}^{l}, \\
    \mathbf{S}_{t}^{l}
    &=\frac{1}{D}\operatorname{round}\!\left[
    \operatorname{clip}(\mathbf{U}_{t}^{l},0,D)\right], \\
    \mathbf{H}_{t}^{l}
    &=\mathbf{U}_{t}^{l}-D\mathbf{S}_{t}^{l},
\end{align}
where $\mathbf{X}_{t}^{l}$, $\mathbf{U}_{t}^{l}$, $\mathbf{S}_{t}^{l}$, and $\mathbf{H}_{t}^{l}$ denote the input, pre-firing membrane potential, spike output, and residual membrane potential, respectively; $\beta^{l}\in(0,1)$ is the decay factor, and $D$ is the maximum integer firing level. At inference, each integer spike is unfolded into $D$ virtual binary spikes:
\begin{equation}
    \mathbf{S}_{t}^{l}
    =\frac{1}{D}\sum_{d=1}^{D}\mathbf{S}_{t}^{l}[d],
    \qquad \mathbf{S}_{t}^{l}[d]\in\{0,1\},
\end{equation}
so subsequent synaptic operations remain implementable as spike-triggered accumulations.

A fixed or globally learned decay applies identical temporal retention to all active locations and cannot accommodate heterogeneous motion patterns. We therefore propose the Adaptive Integer Leaky Integrate-and-Fire (AI-LIF) neuron. Given $\mathbf{X}_{t}^{l}\in\mathbb{R}^{N_l\times C_l}$ for $N_l$ active voxels, AI-LIF predicts voxel-wise decay factors as
\begin{align}
    \boldsymbol{\beta}_{t}^{l}
    &=\sigma\!\left(
    \mathbf{X}_{t}^{l}\mathbf{w}_{\beta}^{l}+b_{\beta}^{l}
    \right)\in(0,1)^{N_l\times1}, \\
    \mathbf{U}_{t}^{l}
    &=\mathbf{X}_{t}^{l}
    +\boldsymbol{\beta}_{t}^{l}\odot\mathbf{H}_{t-1}^{l},
\end{align}
where $\mathbf{w}_{\beta}^{l}\in\mathbb{R}^{C_l\times1}$ and $b_{\beta}^{l}$ are learnable parameters. Although the gate parameters are fixed after training, $\boldsymbol{\beta}_{t}^{l}$ is recomputed for every input and timestep, enabling adaptive temporal memory at inference while preserving integer-valued training and binary spike-driven inference.

\begin{table*}[!t]
\centering
{
\small
\setlength{\tabcolsep}{2.0pt}
\begin{tabular}{@{}lcccccccc@{}}
\toprule
Methods & Publication & Event Rep. & IoU (\%) $\uparrow$ & ACC (\%) $\uparrow$ & $P_d$ (\%) $\uparrow$ & $F_a$ ($10^{-4}$) $\downarrow$ & Params. & Runtime (ms) $\downarrow$ \\
\midrule
SSD~\cite{liuSSDSingleShot2016} & ECCV & Event Count & 25.31 & 28.56 & 26.31 & 486.63 & 25.2M & 2113 \\
Faster R-CNN~\cite{renFasterRCNNTowards2017} & TPAMI & Event Count & 26.93 & 29.68 & 27.39 & 689.68 & 41.2M & 3962 \\
Deformable DETR~\cite{zhuDeformableDETRDeformable2021} & ICLR & Event Count & 30.35 & 33.63 & 31.64 & 631.37 & 39.8M & 3136 \\
YOLOv10-S~\cite{wangYOLOv10RealTime2024} & NeurIPS & Event Count & 32.55 & 33.39 & 32.18 & 589.67 & 7.3M & 1627 \\
\midrule
EMS-YOLO~\cite{suDeepDirectlyTrainedSpiking2023} & ICCV & Event Frames & 36.77 & 42.92 & 50.68 & 112.36 & 3.3M & 1229 \\
Spike-YOLO~\cite{luoIntegerValuedTrainingSpikeDriven2024} & ECCV & Event Frames & 43.94 & 48.26 & 59.62 & 55.38 & 69.0M & 1883 \\
GET~\cite{pengGETGroupEvent2023} & ICCV & Group Token & 40.31 & 48.91 & 60.73 & 46.35 & 18.4M & 2168 \\
RED~\cite{perotLearningDetectObjects2020} & NeurIPS & Voxel Grid & 35.99 & 45.54 & 53.76 & 102.27 & 24.1M & 3427 \\
RVT~\cite{gehrigRecurrentVisionTransformers2023} & CVPR & Voxel Grid & 43.21 & 51.38 & 60.35 & 55.68 & 9.9M & 1737 \\
SAST~\cite{pengSceneAdaptiveSparse2024} & CVPR & Voxel Grid & 34.31 & 40.22 & 51.21 & 150.32 & 18.5M & 3075 \\
\midrule
KPConv~\cite{thomasKPConvFlexibleDeformable2019} & ICCV & Points & 48.19 & 57.28 & 68.59 & 16.32 & 50.1M & 562 \\
RandLA-Net~\cite{huRandLANetEfficientSemantic2020} & CVPR & Points & 50.32 & 59.29 & 70.56 & 6.95 & \textbf{1.2M} & 353 \\
COSeg~\cite{anRethinkingFewShot3D2024} & CVPR & Points & 51.89 & 60.93 & 71.32 & 9.21 & 23.4M & 364 \\
Ev-SpSegNet~\cite{chenEventbasedTinyObject2025} & ICCV & Points & 55.18 & 65.02 & 77.53 & 1.63 & 4.0M & \underline{35.9} \\
SpTopoNet~\cite{heTowardsPersistenceLearning2026} & CVPR & Points & 66.62 & 74.43 & \underline{83.36} & 1.29 & 4.4M & 56.5 \\
\rowcolor{oursgreen}
\textbf{S\textsuperscript{2}-POEM-F (Fast)} & --- & Points & \underline{77.87} & \underline{79.65} & 81.85 & \textbf{0.077} & 2.2M & \textbf{28.3} \\
\rowcolor{oursgreen}
\textbf{S\textsuperscript{2}-POEM-A (Accuracy)} & --- & Points & \textbf{81.65} & \textbf{83.88} & \textbf{85.25} & \underline{0.082} & \underline{1.8M} & 51.7 \\
\bottomrule
\end{tabular}
}
\caption{Quantitative comparison with state-of-the-art methods on the EV-UAV dataset. Best and second-best results are bold and underlined, respectively. Results of existing methods are taken from the official benchmark or corresponding publications.}
\label{tab:sota}
\end{table*}

\subsection{Spiking Sparse Conv Block}
\label{sec:ssconvblock}

SSConvBlocks are used within the two polarity branches of POEM to aggregate sparse spatiotemporal context. Each block combines AI-LIF neurons with sparse convolutions: AI-LIF propagates information across neuronal timesteps, while sparse convolution transforms only active voxels.

For brevity, we denote AI-LIF by $\mathcal{SN}$ and define the Spiking Sparse Convolution (SSC) at layer $l$ as
\begin{equation}
    \operatorname{SSC}_{d}^{l}
    \!\left(\mathbf{X}_{t}^{l},\mathbf{H}_{t-1}^{l}\right)
    =
    \operatorname{SC}_{d}^{l}\!\left(
    \mathcal{SN}^{l}\!\left(
    \mathbf{X}_{t}^{l},\mathbf{H}_{t-1}^{l}\right)\right),
\end{equation}
where $\operatorname{SC}_{d}^{l}$ denotes sparse convolution with dilation rate $d$. The spike output is propagated to the next convolutional layer, while the residual state $\mathbf{H}_{t}^{l}$ is retained for the next neuronal timestep. Normalization is omitted for brevity.

Because sparse convolution propagates features only through active neighborhoods~\cite{grahamSubmanifoldSparseConv2018}, small local kernels may fail to connect motion-related events separated by empty regions. SSConvBlock therefore employs grouped dilated SSC to aggregate multi-scale sparse context. The input channels are first expanded by a point-wise SSC:
\begin{equation}
    \mathbf{Z}_{t}^{l}
    =\operatorname{SSC}_{1\times1}^{l}
    \!\left(\mathbf{X}_{t}^{l},\mathbf{H}_{t-1}^{l}\right).
\end{equation}
The expanded features are evenly divided into $K$ channel groups and processed with different dilation rates:
\begin{equation}
    \mathbf{G}_{t}^{l}
    =\operatorname{Concat}_{k=1,\ldots,K}
    \left[
    \operatorname{SSC}_{3\times3,d_k}^{l}
    \!\left(\mathbf{Z}_{t}^{l,(k)}\right)
    \right],
\end{equation}
where $\mathbf{Z}_{t}^{l,(k)}$ is the $k$-th channel group and $d_k$ is its dilation rate. Finally, the grouped features are recalibrated and projected, followed by residual fusion:
\begin{equation}
    \mathbf{Y}_{t}^{l}
    =\operatorname{SSC}_{1\times1}^{l}\!\left(
    \operatorname{SE}(\mathbf{G}_{t}^{l})\right)
    +\operatorname{SSC}_{1\times1}^{l}(\mathbf{X}_{t}^{l}),
\end{equation}
where $\operatorname{SE}(\cdot)$ denotes channel recalibration. The resulting block captures multi-scale motion context while preserving event sparsity and spike-driven computation.

\section{Experiments}

\subsection{Experimental Settings}

\paragraph{Dataset.}
To the best of our knowledge, EV-UAV~\cite{chenEventbasedTinyObject2025} is the only large-scale benchmark providing event-level annotations for small object detection in realistic anti-UAV scenarios. It contains 147 sequences and over 20.3 million event-level target annotations across diverse motion, illumination, and backgrounds. Its targets are difficult to distinguish from background activity due to their extremely small spatial extent: they average only $6.8 \times 5.4$ pixels, and all are smaller than $32 \times 32$ pixels. We use the official 99/24/24-sequence split for training, validation, and testing, respectively, and report IoU and ACC for event-wise segmentation together with $P_d$ and $F_a$ for target localization.

\paragraph{Implementation Details.}
Each sample is an 8-second event stream voxelized at a resolution of $1~\mathrm{pixel} \times 1~\mathrm{pixel} \times 1~\mathrm{ms}$. Our models are trained from scratch for 50 epochs with a batch size of 1 using Adam~\cite{kingmaAdamMethodStochastic2015}. The initial learning rate of $10^{-3}$ is reduced tenfold every 10 epochs. We use the STC loss~\cite{chenEventbasedTinyObject2025} with $k=3$, $\tau=5$, and $\gamma=2$. The maximum integer firing level of spiking neurons is $D=4$. The checkpoint with the highest validation IoU is used for testing. Experiments are implemented in PyTorch on a single NVIDIA RTX 3090 GPU.

\subsection{Comparison with State of the Art}

\paragraph{Quantitative Results.}
As shown in Table~\ref{tab:sota}, $\mathrm{S}^{2}$-POEM-A achieves the best overall performance, surpassing the previous state-of-the-art SpTopoNet~\cite{heTowardsPersistenceLearning2026} by 15.03\% and 9.45\% in IoU and ACC, respectively. Meanwhile, $\mathrm{S}^{2}$-POEM-F achieves the fastest runtime of 28.3~ms and the lowest $F_a$ of $0.077 \times 10^{-4}$, while still substantially outperforming existing methods in IoU and ACC. Notably, $\mathrm{S}^{2}$-POEM-A and $\mathrm{S}^{2}$-POEM-F contain only 1.8M and 2.2M parameters, respectively, demonstrating the high performance, fast inference, and compact model size of our framework.

\begin{figure*}[!t]
\centering
\includegraphics[width=0.98\textwidth]{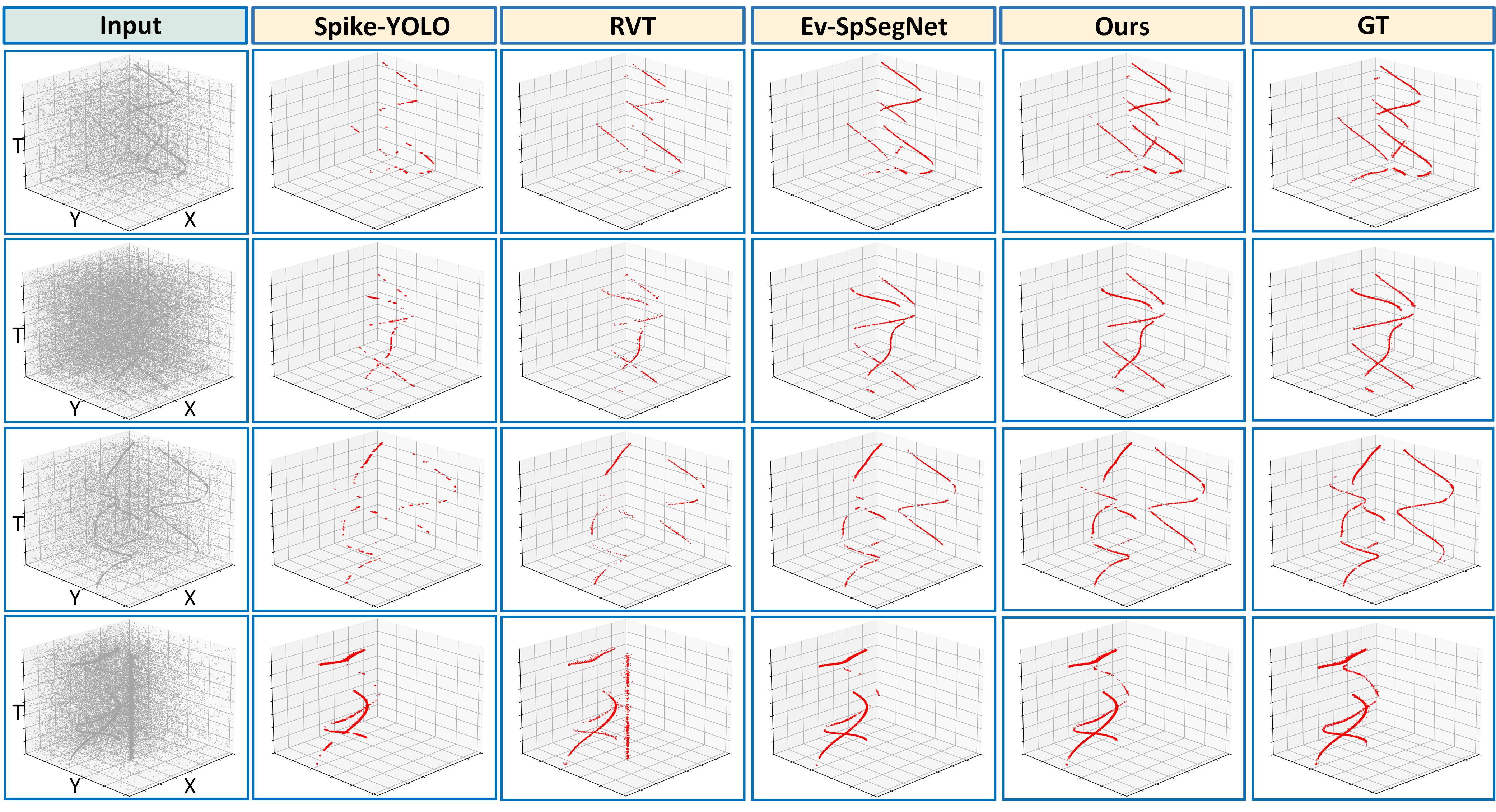}
\caption{Qualitative comparison on the EV-UAV dataset. Our approach achieves more complete target motion trajectories while suppressing false alarms.}
\label{fig:qualitative}
\end{figure*}

\paragraph{Qualitative Results.}
As illustrated in Figure~\ref{fig:qualitative}, existing methods frequently produce fragmented trajectories, missed detections, or background responses. In contrast, our method recovers more complete target trajectories that closely match the ground truth while effectively suppressing background noise, demonstrating its ability to enhance motion-consistent target responses.

\subsection{Ablation Studies}
\label{sec:ablation}

\begin{table}[!t]
\centering
{
\small
\setlength{\tabcolsep}{2.4pt}
\begin{tabular}{@{}ccccccccc@{}}
\toprule
\multirow{2}{*}{Intra} & \multicolumn{2}{c}{Inter}
& \multicolumn{1}{c}{\multirow{2}{*}{IoU}}
& \multicolumn{1}{c}{\multirow{2}{*}{ACC}}
& \multicolumn{1}{c}{\multirow{2}{*}{$P_d$}}
& \multicolumn{1}{c}{\multirow{2}{*}{$F_a$}}
& \multicolumn{1}{c}{\multirow{2}{*}{Param.}}
& \multicolumn{1}{c}{\multirow{2}{*}{Time}} \\
\cmidrule(lr){2-3}
& I-LIF & AI-LIF & & & & & & \\
\midrule
\rowcolor{oursgreen}
\multicolumn{9}{c}{\textbf{S\textsuperscript{2}-POEM-F}} \\
& & & 65.84 & 70.31 & 73.26 & 0.45 & {\bfseries 2.11} & {\bfseries 14.2} \\
\checkmark & & & 71.45 & 76.91 & 74.67 & 0.35 & 2.18 & 22.4 \\
\checkmark & \checkmark & & 72.66 & {\bfseries 79.81} & 81.43 & 0.49 & 2.18 & 27.8 \\
\checkmark & & \checkmark & {\bfseries 77.87} & 79.65 & {\bfseries 81.85} & {\bfseries 0.077} & 2.19 & 28.3 \\
\midrule
\rowcolor{oursgreen}
\multicolumn{9}{c}{\textbf{S\textsuperscript{2}-POEM-A}} \\
& & & 77.45 & 78.50 & 80.05 & {\bfseries 0.043} & {\bfseries 1.64} & {\bfseries 36.2} \\
\checkmark & & & 76.61 & 77.88 & 77.66 & 0.053 & 1.74 & 43.8 \\
\checkmark & \checkmark & & 78.04 & 79.29 & 82.44 & 0.051 & 1.74 & 51.4 \\
\checkmark & & \checkmark & {\bfseries 81.65} & {\bfseries 83.88} & {\bfseries 85.25} & 0.082 & 1.75 & 51.7 \\
\bottomrule
\end{tabular}
}
\caption{Component ablations on the EV-UAV dataset. POEM consists of Intra-Polarity Spatiotemporal Aggregation (Intra) and Inter-Polarity Spiking Interaction (Inter). Inter operates on the polarity branches organized by Intra.}
\label{tab:ablation}
\end{table}

\paragraph{Contribution of Components.}
As shown in Table~\ref{tab:ablation}, Intra-Polarity Spatiotemporal Aggregation (Intra) improves the IoU of $\mathrm{S}^{2}$-POEM-F by 5.61\% by extracting coherent patterns within each polarity branch. In contrast, Intra alone slightly degrades $\mathrm{S}^{2}$-POEM-A. Since its backbone already captures rich multi-scale context, merely decoupling the two polarities and aggregating them independently, without subsequent interaction, disrupts their complementary motion cues. Introducing Inter-Polarity Spiking Interaction (Inter) is therefore essential for reconnecting the organized polarity branches and consistently improves both variants, particularly in $P_d$. This effect is especially evident in $\mathrm{S}^{2}$-POEM-A, where the complete POEM raises IoU from 77.45\% to 81.65\% despite the degradation caused by Intra alone.

Replacing I-LIF with AI-LIF further improves IoU and $P_d$ in both variants, confirming that feature-conditioned leakage better accommodates heterogeneous motion patterns than fixed neuronal dynamics. Overall, the complete design improves IoU by 12.03\% and 4.20\% for $\mathrm{S}^{2}$-POEM-F and $\mathrm{S}^{2}$-POEM-A, respectively.

\paragraph{Efficiency Analysis.}
POEM adds only 0.08M and 0.11M parameters to the F and A variants, respectively. Despite having fewer parameters, the A variant runs slower because its grouped dilated spiking sparse convolutions require more sparse branches and neighborhood accesses. Thus, the F variant prioritizes inference speed, whereas the A variant exploits stronger multi-scale context for higher accuracy.

\subsection{Experimental Analysis}

\paragraph{Generality across ANN and SNN Backbones.}
To evaluate POEM as a plug-and-play module, we integrate it into the point-based ANN Ev-SpSegNet~\cite{chenEventbasedTinyObject2025}, the frame-based ANN YOLOv10-S~\cite{wangYOLOv10RealTime2024}, and the SNN Spike-YOLO~\cite{luoIntegerValuedTrainingSpikeDriven2024}. As shown in Table~\ref{tab:generality}, POEM improves their IoU by 10.04\%, 21.92\%, and 4.82\%, respectively, while consistently reducing false alarms with only 0.2M additional parameters. Table~\ref{tab:sota} uses official EV-UAV benchmark results for the baselines. Our reproduced results in Table~\ref{tab:generality} are broadly consistent, with differences due to model size (e.g., Spike-YOLO-L versus Spike-YOLO-S) and training randomness.

YOLOv10-S benefits the most because POEM recovers fine-grained temporal and polarity cues lost during event accumulation. The gains on Ev-SpSegNet and Spike-YOLO further show that polarity-encoded motion cues complement both point-based spatiotemporal modeling and intrinsic SNN dynamics through organized cross-polarity interaction. These results demonstrate the generality of POEM across ANN and SNN backbones as well as point- and frame-based event representations.

\begin{table}[t]
\centering
{
\small
\setlength{\tabcolsep}{1.65pt}
\renewcommand{\arraystretch}{1.08}
\begin{tabular}{@{}lcccccc@{}}
\toprule
\multicolumn{1}{c}{Methods} & Backbone
& \multicolumn{1}{c}{IoU}
& \multicolumn{1}{c}{ACC}
& \multicolumn{1}{c}{$P_d$}
& \multicolumn{1}{c}{$F_a$}
& \multicolumn{1}{c}{Param.} \\
\midrule
Ev-SpSegNet & ANN     & 55.18 & 65.02 & 77.53 & 1.63  & 4.00 \\
\rowcolor{black!7}
\textbf{+\kern0.15em POEM} & SNN--ANN & {\bfseries 65.22} & {\bfseries 72.82} & {\bfseries 79.65} & {\bfseries 0.80} & 4.20 \\
\midrule
YOLOv10-S    & ANN     & 29.05 & 43.40 & 48.12 & 21.27 & 8.00 \\
\rowcolor{black!7}
\textbf{+\kern0.15em POEM} & SNN--ANN & {\bfseries 50.97} & {\bfseries 72.37} & {\bfseries 77.71} & {\bfseries 11.39} & 8.20 \\
\midrule
Spike-YOLO   & SNN     & 45.75 & 46.74 & 50.93 & 0.16  & 23.10 \\
\rowcolor{black!7}
\textbf{+\kern0.15em POEM} & SNN     & {\bfseries 50.57} & {\bfseries 51.83} & {\bfseries 55.28} & {\bfseries 0.15} & 23.30 \\
\bottomrule
\end{tabular}
}
\caption{Generality of POEM across diverse ANN and SNN backbones.}
\label{tab:generality}
\end{table}

\paragraph{Effectiveness of AI-LIF.}
\label{sec:ai_lif}
Table~\ref{tab:ai_lif} compares AI-LIF with I-LIF variants using fixed or globally learnable leakage. Both variants impose identical temporal retention across active voxels, whereas AI-LIF predicts feature-conditioned leakage for each voxel. Its consistent gains on $\mathrm{S}^{2}$-POEM-F and $\mathrm{S}^{2}$-POEM-A demonstrate that locally adaptive neuronal dynamics better accommodate heterogeneous motion patterns.

\begin{table}[t]
\centering
{
\small
\setlength{\tabcolsep}{1.5pt}
\renewcommand{\arraystretch}{1.08}
\begin{tabular}{@{}cccccccc@{}}
\toprule
\multirow{2}{*}{Methods}
& \multicolumn{3}{c}{Leakage Mechanism}
& \multirow{2}{*}{IoU}
& \multirow{2}{*}{ACC}
& \multirow{2}{*}{$P_d$}
& \multirow{2}{*}{$F_a$} \\
\cmidrule(lr){2-4}
& Fixed & Learnable & Adaptive & & & & \\
\midrule
\multirow{3}{*}{\textbf{S\textsuperscript{2}-POEM-F}}
& \checkmark & & & 72.66 & \textbf{79.81} & 81.43 & 0.49 \\
& & \checkmark & & 75.64 & 77.93 & 78.04 & 0.11 \\
& & \checkmark & \checkmark & \textbf{77.87} & 79.65 & \textbf{81.85} & \textbf{0.077} \\
\midrule
\multirow{3}{*}{\textbf{S\textsuperscript{2}-POEM-A}}
& \checkmark & & & 78.04 & 79.29 & 82.44 & \textbf{0.051} \\
& & \checkmark & & 78.19 & 80.35 & 83.11 & 0.089 \\
& & \checkmark & \checkmark & \textbf{81.65} & \textbf{83.88} & \textbf{85.25} & 0.082 \\
\bottomrule
\end{tabular}
}
\caption{Comparison of different leakage mechanisms in spiking neurons.}
\label{tab:ai_lif}
\end{table}

\paragraph{Impact of Neuronal-State Transfer Direction.}
Using $\mathrm{S}^{2}$-POEM-A, Table~\ref{tab:direction} compares positive-to-negative ($+\!\rightarrow\!-$) and negative-to-positive ($-\!\rightarrow\!+$) neuronal-state transfer. Their comparable overall performance indicates that the method is not sensitive to transfer direction, because intra-polarity spatiotemporal aggregation provides well-organized features from both polarity branches before neuronal interaction, reducing dependence on a particular transfer order.

\begin{table}[!t]
\centering
{
\small
\setlength{\tabcolsep}{5.0pt}
\renewcommand{\arraystretch}{1.08}
\begin{tabular}{@{}ccccc@{}}
\toprule
Direction & IoU (\%) $\uparrow$ & ACC (\%) $\uparrow$ & $P_d$ (\%) $\uparrow$ & $F_a$ ($10^{-4}$) $\downarrow$ \\
\midrule
$+\!\rightarrow\!-$ & \textbf{81.65} & 83.88 & \textbf{85.25} & \textbf{0.082} \\
$-\!\rightarrow\!+$ & 81.52 & \textbf{85.43} & 83.79 & 0.19 \\
\bottomrule
\end{tabular}
}
\caption{Impact of neuronal-state transfer direction during inter-polarity interaction in $\mathrm{S}^{2}$-POEM-A.}
\label{tab:direction}
\end{table}

\paragraph{Impact of POEM Depth.}
\label{sec:poem_depth}
Table~\ref{tab:poem_depth} examines the POEM depth $N$, where each depth stage couples one intra-polarity aggregation block in each polarity branch with five inter-polarity spiking neurons; $N=0$ denotes the backbone without POEM. Both variants improve up to $N=2$, indicating that moderate depth progressively strengthens intra-polarity aggregation and inter-polarity interaction, but degrade at $N=3$. The drop at $N=3$ suggests that motion coherence has a limited spatiotemporal range: deeper stacking incorporates more background noise into the receptive field, whose propagation through intra- and inter-polarity coupling weakens fine-grained target patterns.

\begin{table}[!t]
\centering
{
\small
\setlength{\tabcolsep}{1.2pt}
\renewcommand{\arraystretch}{1.0}
\begin{tabular}{@{}ccccccc@{}}
\toprule
Methods & $N$ & IoU (\%) & ACC (\%) & $P_d$ (\%) & $F_a$ ($10^{-4}$) & Param. \\
\midrule
\multirow{4}{*}{\textbf{S\textsuperscript{2}-POEM-F}}
& 0 & 65.84 & 70.31 & 73.26 & 0.45 & \textbf{2.11M} \\
& 1 & 75.81 & 79.56 & 80.53 & 0.19 & 2.14M \\
& 2 & \textbf{77.87} & \textbf{79.65} & \textbf{81.85} & \textbf{0.077} & 2.19M \\
& 3 & 71.96 & 77.96 & 73.35 & 0.37 & 2.24M \\
\midrule
\multirow{4}{*}{\textbf{S\textsuperscript{2}-POEM-A}}
& 0 & 77.45 & 78.50 & 80.05 & \textbf{0.043} & \textbf{1.64M} \\
& 1 & 78.42 & 81.97 & 84.35 & 0.17 & 1.70M \\
& 2 & \textbf{81.65} & \textbf{83.88} & \textbf{85.25} & 0.082 & 1.75M \\
& 3 & 78.15 & 81.34 & 83.99 & 0.15 & 1.80M \\
\bottomrule
\end{tabular}
}
\caption{Impact of POEM depth $N$ on both variants.}
\label{tab:poem_depth}
\end{table}

\begin{table}[!t]
\centering
{
\small
\setlength{\tabcolsep}{3.2pt}
\renewcommand{\arraystretch}{1.0}
\begin{tabular}{@{}ccccc@{}}
\toprule
Methods & MAC (G) & AC (G) & Firing Rate & Energy (mJ) \\
\midrule
Ev-SpSegNet & 15.90 & 0 & -- & 73.13 ($1\times$) \\
Spike-YOLO & 0.073 & 13.32 & 32.40\% & 12.33 ($5.93\times$) \\
\textbf{S\textsuperscript{2}-POEM-A} & 0.063 & 2.94 & 21.25\% & {\bfseries\boldmath 2.94 (24.87$\times$)} \\
\bottomrule
\end{tabular}
}
\caption{Theoretical inference energy comparison.}
\label{tab:energy}
\end{table}

\paragraph{Energy Efficiency Analysis.}
\label{sec:energy}
Following common practice in SNN studies, we estimate theoretical inference energy using 4.6\,pJ and 0.9\,pJ for each 32-bit multiply--accumulate (MAC) and accumulate (AC) operation, respectively~\cite{horowitzComputingEnergyProblem2014,rathiDietSNNLowLatency2021}. As shown in Table~\ref{tab:energy}, Ev-SpSegNet and Spike-YOLO consume 73.13\,mJ and 12.33\,mJ per inference, whereas $\mathrm{S}^{2}$-POEM-A consumes only 2.94\,mJ, making it $24.87\times$ and $4.19\times$ more energy-efficient than the two baselines, respectively. This advantage arises from joint sparsity in event voxels and neuronal activations: sparse convolution restricts computation to active voxels, while the low firing rate of 21.25\% further reduces synaptic operations.

\section{Conclusion}
\label{sec:conclusion}
In this paper, we identify polarity-encoded motion cues as a key discriminative feature for EVSOD and propose $\mathrm{S}^{2}$-POEM, a spiking sparse convolutional framework that effectively exploits them. Its core component, POEM, is a plug-and-play module that decouples positive and negative polarities, aggregates intra-polarity spatiotemporal structures, and models inter-polarity interactions through spiking neuron dynamics. We further introduce AI-LIF with voxel-wise gated leakage modulation to accommodate heterogeneous motion patterns. By effectively leveraging polarity information, our SNN achieves superior detection performance over ANN-based methods, motivating the extension of polarity-encoded motion learning to broader event-based perception tasks and neuromorphic deployment.

\clearpage
\section*{Acknowledgments}
This work was supported by the General Program of the China Postdoctoral Science Foundation (Grant No.~2026M800138).
We thank the anonymous reviewers for their constructive feedback.

\FloatBarrier

\appendix
\raggedbottom
\twocolumn[{\centering\LARGE\bfseries Appendix\par\medskip}]

\section{Additional Experimental Analysis}
\label{app:experiments}
\subsection{Results on ESOD-real}
\label{app:esod}
ESOD-real, the real-world subset of ESOD~\cite{liangESODEventBasedSmall2025},
provides over 55,000 2D bounding boxes. Following
EV-UAV~\cite{chenEventbasedTinyObject2025}, we extend each box over its
frame interval $\Delta t$ and label the enclosed events as foreground
and all others as background.

\begin{table}[!h]
    \centering
    \small
    \setlength{\tabcolsep}{2pt}
    \renewcommand{\arraystretch}{1.14}
    \begin{tabular*}{\linewidth}{@{\extracolsep{\fill}}lcccccc@{}}
        \toprule
        Method & Th. & IoU & ACC & $P_d$ & $F_a$ & Param. \\
        \midrule
        \multirow{3}{*}{Ev-SpSegNet}
        & 0.9          & 46.77          & 47.50          & 67.28          & \textbf{0.003} & \multirow{3}{*}{4.0M} \\
        & 0.5          & 59.58          & 63.10          & 83.52          & \textbf{0.010} & \\
        & 0.0106$^{*}$ & 69.92          & 90.53          & \textbf{97.60} & 0.054          & \\
        \addlinespace
        \multirow{3}{*}{$\mathrm{S}^{2}$-POEM-A}
        & 0.9          & \textbf{83.07} & \textbf{87.22} & \textbf{83.29} & 0.008          & \multirow{3}{*}{\textbf{1.8M}} \\
        & 0.5          & \textbf{87.38} & \textbf{93.85} & \textbf{89.88} & 0.012          & \\
        & 0.3251$^{*}$ & \textbf{88.07} & \textbf{96.19} & 92.77          & \textbf{0.015} & \\
        \bottomrule
    \end{tabular*}
    \caption{ESOD-real results at fixed and IoU-optimal ($^{*}$) thresholds.
    IoU, ACC, and $P_d$ are percentages. We report $F_a$ in units of $10^{-4}$.
    Bold indicates the better value at each setting.}
    \label{tab:esod_real}
\end{table}

At the default threshold of 0.9, $\mathrm{S}^{2}$-POEM-A outperforms
Ev-SpSegNet by 36.30 percentage points in IoU and 39.72 points in ACC
(Table~\ref{tab:esod_real}). At 0.5, its IoU is only 0.69 points below
its peak, compared with 10.34 points for Ev-SpSegNet. At their respective
IoU-optimal thresholds, our model achieves higher IoU and fewer false
alarms, although its $P_d$ is 4.83 points lower.

\subsection{Grouped Dilated Spiking Sparse Convolution}
\label{app:gdssc}
Table~\ref{tab:gdssc} compares the two backbones without POEM on EV-UAV.
Only the A backbone uses grouped dilated spiking sparse convolution
(GDSSC, Section~\ref{sec:ssconvblock}).

\begin{table}[!h]
    \centering
    \small
    \renewcommand{\arraystretch}{1.15}
    \setlength{\tabcolsep}{1.9pt}
    \begin{tabular*}{\linewidth}{@{\extracolsep{\fill}}cccccccc@{}}
        \toprule
        Model & GDSSC & IoU & ACC & $P_d$ & $F_a$ & Params. & Time \\
        \midrule
        F & No  & 65.84 & 70.31 & 73.26 & 0.45 & 2.11M & \textbf{14.2} \\
        A & Yes & \textbf{77.45} & \textbf{78.50} & \textbf{80.05} & \textbf{0.043} & \textbf{1.64M} & 36.2 \\
        \bottomrule
    \end{tabular*}
    \caption{Backbones without POEM on EV-UAV. Units follow Table~\ref{tab:esod_real}, with runtime in ms.}
    \label{tab:gdssc}
\end{table}

Compared with F, the A backbone gains 11.61, 8.19, and 6.79 percentage
points in IoU, ACC, and $P_d$, respectively. It reduces $F_a$ from 0.45
to 0.043 in units of $10^{-4}$ and uses 0.47M fewer parameters. Grouping
limits the parameter count, but additional branches and neighborhood
accesses increase runtime from 14.2 to 36.2~ms.

The A backbone alone exceeds the 66.62\% IoU of
SpTopoNet~\cite{heTowardsPersistenceLearning2026}. Adding POEM raises
IoU from 65.84\% to 77.87\% for F and from 77.45\% to 81.65\% for A
(Table~\ref{tab:poem_depth}), yielding gains of 12.03 and 4.20 percentage
points, respectively.

\subsection{Effect of Normalization}
\label{app:normalization}
Inspired by scene-shared normalization in
EviLift~\cite{yangCoherenceCanMislead2026}, we compare batch normalization
(BN) and group normalization (GN) with $G=1$ in $\mathrm{S}^{2}$-POEM-A.
The BN row in Table~\ref{tab:normalization} reproduces the result in
Table~\ref{tab:sota}.
On EV-UAV, GN raises IoU by 6.19 percentage points and improves ACC
and $P_d$, though the false alarm rate also rises.

\begin{table}[!h]
    \centering
    \small
    \renewcommand{\arraystretch}{1.12}
    \setlength{\tabcolsep}{1.6pt}
    \begin{tabular*}{\linewidth}{@{\extracolsep{\fill}}lccccc@{}}
        \toprule
        Method & Norm. & IoU $\uparrow$ & ACC $\uparrow$ & $P_d$ $\uparrow$ & $F_a$ $\downarrow$ \\
        \midrule
        $\mathrm{S}^{2}$-POEM-A & BN & 81.65 & 83.88 & 85.25 & \textbf{0.082} \\
        $\mathrm{S}^{2}$-POEM-A & GN ($G{=}1$) & \textbf{87.84} & \textbf{92.90} & \textbf{91.66} & 0.300 \\
        \midrule
        \multicolumn{2}{l}{Difference (GN $-$ BN)} & $+6.19$ & $+9.02$ & $+6.41$ & $+0.218$ \\
        \bottomrule
    \end{tabular*}
    \caption{Normalization on EV-UAV. IoU, ACC, and $P_d$ are percentages,
    with differences in percentage points. $F_a$ is in units of $10^{-4}$.}
    \label{tab:normalization}
\end{table}

GN is well suited to small-batch training~\cite{wuGroupNormalization2018}.
With a batch size of one, BN estimates each channel's statistics from
the active voxels of a single event sequence. As event density and
background activity vary across scenes, the running statistics used at
inference may poorly represent a new sequence. With $G=1$, GN computes
a shared mean and variance over all channels and active voxels of the
current sequence during both training and inference. This common scale may help preserve relative
response strengths across channels as the scene changes.

\section{Delay-Dependent Polarity Correlation}
\label{app:delay}
\begin{figure}[t]
    \centering
    \includegraphics[width=0.98\columnwidth]{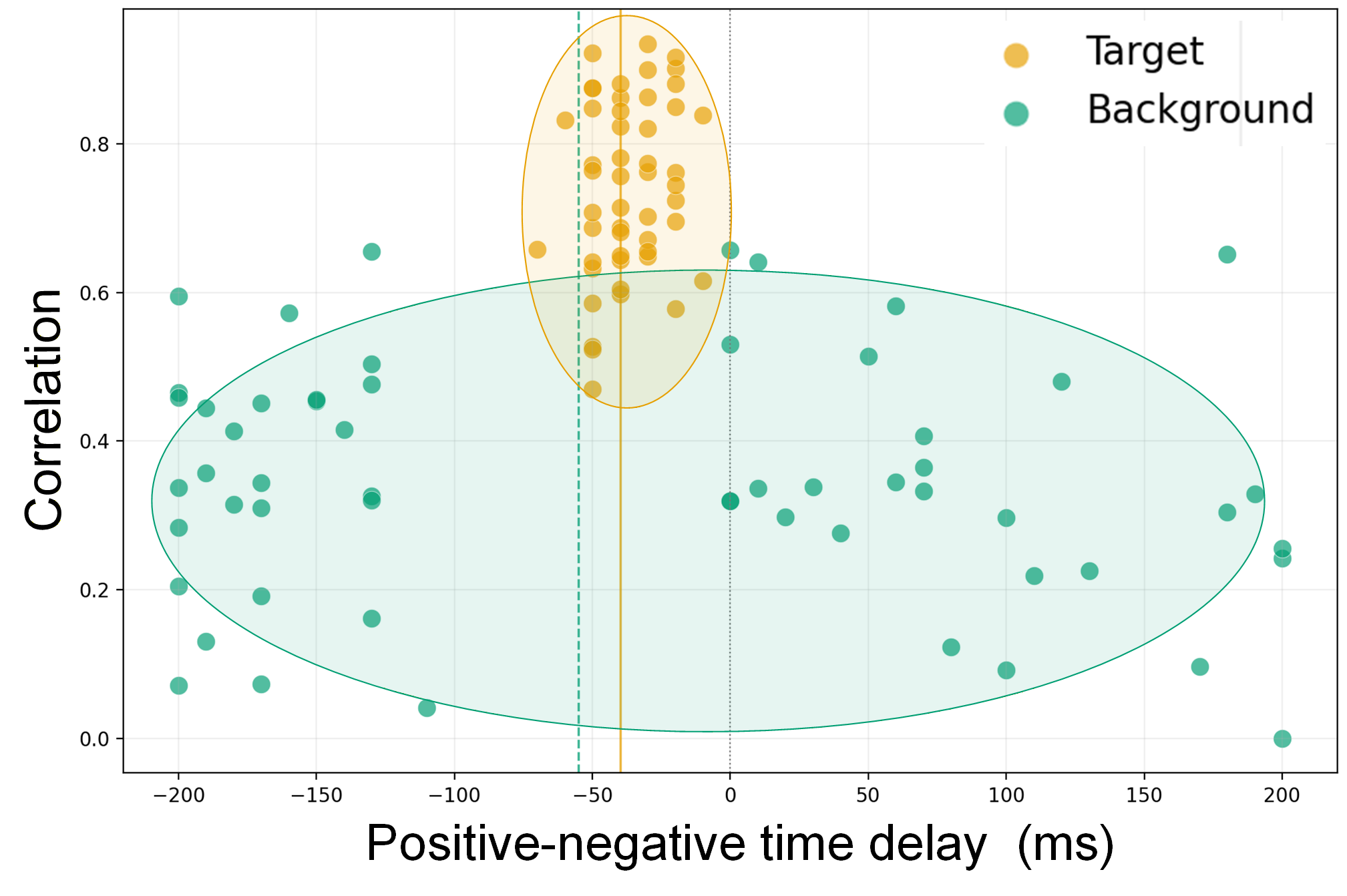}
    \caption{Distribution of peak correlations and delays. Each point
    represents one target or background window from
    Figure~\ref{fig:polarity_analysis}(b).}
    \label{fig:peak_correlation}
\end{figure}

Figures~\ref{fig:polarity_analysis}(b) and~\ref{fig:peak_correlation}
summarize the same 120 local spatiotemporal windows. Each window covers
$10\times10$ pixels over 500~ms. We count positive and negative events
separately in 50 consecutive 10-ms bins to obtain $s^{+}(t)$ and $s^{-}(t)$,
then compute their lagged Pearson correlation $R_{+-}(\tau)$ using
Equation~\eqref{eq:polarity-corr}.

For Figure~\ref{fig:polarity_analysis}(b), we average the correlation
curves at each delay, separately for target and background windows.
For Figure~\ref{fig:peak_correlation}, we extract the peak correlation
$\rho^{*}$ and its delay $\tau^{*}$ from each window's own curve,
\begin{equation}
    \rho^{*}=\max_{\tau} R_{+-}(\tau), \qquad
    \tau^{*}=\arg\max_{\tau} R_{+-}(\tau).
    \label{eq:peak-correlation}
\end{equation}

As a moving target passes a pixel, its leading and trailing edges can trigger
opposite-polarity events in succession. At any given instant, the two
edges can also trigger opposite-polarity events at different pixels.

In Figure~\ref{fig:peak_correlation}, target windows show strong
correlations that peak mostly between $-50$ and $-20$~ms. Under the sign
convention in Equation~\eqref{eq:polarity-corr}, negative events typically
precede positive events by 20--50~ms in these windows. The delay can
vary with the moving target's apparent size, speed, and direction of motion.
Background windows show weaker peaks scattered across both
positive and negative delays.

\newpage
POEM uses 3D spiking sparse convolutions to aggregate events along the
target trajectory within each polarity. At each voxel, the shared AI-LIF
neuron combines the negative-polarity response with a gated fraction of
the residual membrane potential from the positive branch. POEM can thus
link the two edge responses even when they occur at different times.

\section{Additional Clarifications}
\label{app:protocol}

\paragraph{Sparse-Coordinate Alignment and Shared Branches.}
After voxelization, we take the union of active coordinates and scatter both
polarities onto this common sparse map, zero-filling absent features. This
supports state transfer and routing without densification. Branch weights are
shared because brightening and darkening symmetrically describe the same scene,
providing a common interaction space without redundant parameters.

\paragraph{Grouped Dilated SSC Configuration.}
Each grouped dilated SSC evenly divides the expanded channels into four groups
with dilation rates $d\in\{1,2,3,4\}$. Their outputs are concatenated before
squeeze-and-excitation and point-wise projection. This setting is used
throughout unless stated otherwise.

\paragraph{Baseline Results and Fairness.}
Table~\ref{tab:sota} reports official EV-UAV benchmark results for the
baselines. Our reproduced results in Table~\ref{tab:generality} are
broadly consistent with the benchmark. Differences arise from model size
(e.g., Spike-YOLO-L versus Spike-YOLO-S) and training randomness.
For each pair in Table~\ref{tab:generality}, we use the same data split,
preprocessing, training, and evaluation procedures. The only change
is the addition of POEM.

\newpage
\paragraph{Runtime Protocol.}
Runtime is measured with batch size one on the same NVIDIA RTX~3090 GPU. We
synchronize and average warmed-up test-set forward passes, excluding data
loading and disk I/O. All available implementations use identical inputs and
timing scope.

\paragraph{Decision Threshold.}
Unless stated otherwise, $\mathrm{S}^{2}$-POEM uses a foreground--background
threshold of 0.9. Table~\ref{tab:esod_real} is an explicit threshold sweep.

\section{Limitations}
\label{app:limits}

Our evaluations on EV-UAV and ESOD-real consider stationary event cameras and
motion within the observed scene. Camera ego-motion can generate widespread
polarity events that interfere with the target-specific correlations modeled
by POEM~\cite{yanM2EUAVBenchmark2026}. The effectiveness of our method in this
setting remains unverified. Evaluating motion-on-motion scenarios and improving
robustness to ego-motion-induced interference are important directions for
future work.

\renewcommand{\refname}{Appendix References}
\FloatBarrier

\end{document}